\documentclass[10pt,twocolumn,letterpaper]{article}

\usepackage[pagenumbers]{cvpr} %

\usepackage{multirow}

\usepackage{cuted} %

\usepackage{currfile} %

\usepackage{caption} %

\newcommand{\gain}[1]{\textcolor{ForestGreen}{#1}}

\usepackage{microtype}
\renewcommand{\paragraph}[1]{\par\vspace{.5em}\noindent\textbf{#1}\hspace{.5em}}
\AtBeginDocument{\parfillskip=0pt plus .75\columnwidth\relax}
\definecolor{cvprblue}{rgb}{0.21,0.49,0.74}
\usepackage[pagebackref,breaklinks,colorlinks,allcolors=cvprblue]{hyperref}

\title{Seeing Through in Order: Multi-Layer Depth Estimation\\with Explicit Layer Existence and Raw-Depth Supervision}

\author{Zihao Wang \quad Chuanyi Zhang \quad Wenxin Fang \quad Junming Zhang\\[2pt]
{\normalsize Hohai University}\\
{\tt\small \{250214020010, 20231104, 250214020009, 20241807\}@hhu.edu.cn}
}

\begin{document}
\maketitle
\begin{strip}
\centering
\includegraphics[width=0.92\linewidth]{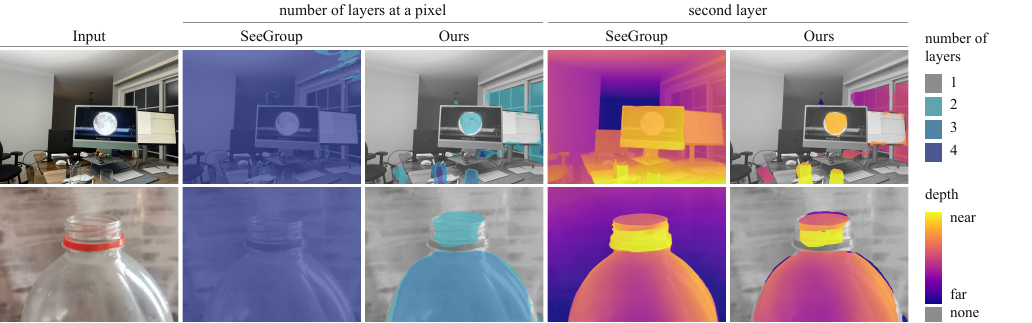}
\captionsetup{hypcap=false}
\captionof{figure}{\textbf{How many layers does a camera ray meet?} Two LayeredDepth validation images with
SeeGroup~\cite{wen2026seegroup} and our final model. Middle: number of predicted layers per pixel, in color over the gray image. Right: depth of the second layer. SeeGroup predicts four layers
at almost every pixel, while our model predicts a second layer mostly where the ray passes through glass.}
\captionsetup{hypcap=true}
\label{fig:teaser}
\end{strip}

\begin{figure*}[t]
\centering
\includegraphics[width=0.93\linewidth]{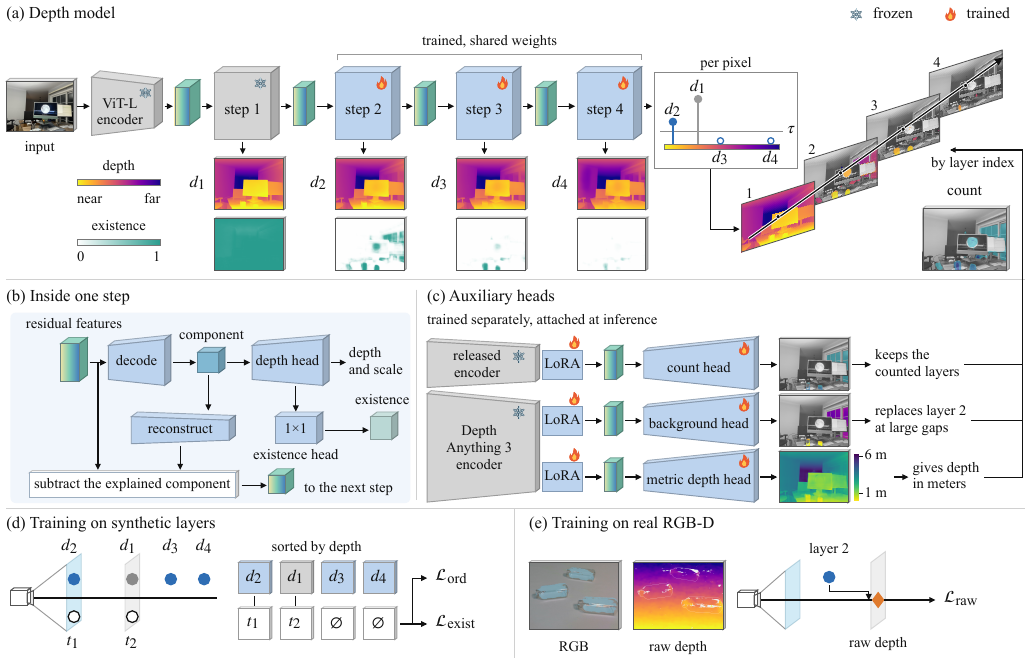}
\caption{\textbf{Overview of OrDepth.} (a) Depth model. The released encoder and the first step are frozen, and steps 2 to 4
share one trained decoder. The outputs are sorted by depth, kept where the existence probability exceeds $\tau$ and
merged when closer than 0.02. (b) One step, with our $1{\times}1$ existence head. (c) Auxiliary heads, attached at
inference by layer index. (d) Training on synthetic layers by rank matching. (e) Training on real RGB-D images, where the raw depth supervises the second sorted layer.}
\label{fig:method}
\end{figure*}

\begin{abstract}
Multi-layer depth estimation predicts the depth of every layer along a camera ray, such as a glass surface and the
scene behind it. Existing single-image methods for transparent surfaces predict a fixed number of depth maps, so the number of layers is not modeled. They are also trained on synthetic data alone, so the layers behind a transparent surface receive no supervision from real images. To address these limitations, we propose \textbf{Ordered Depth (OrDepth)}, a formulation with explicit layer existence that assigns the $k$-th output to the $k$-th nearest layer. OrDepth sorts the predicted depths, matches them to the ground-truth layers by rank, and adds an existence head that predicts whether each layer exists. Because
every output is either a specific layer or absent, the number of layers is given by the existence head and no longer by
a fixed number of depth maps. Since the second output is the second layer, OrDepth adds raw-depth supervision on real
images, where an RGB-D sensor measures the surface behind a transparent object without extra annotation. To the best of our knowledge, OrDepth
is the first multi-layer depth estimation method that uses raw sensor depth to supervise the layer behind a transparent
surface. OrDepth achieves higher overall accuracy than published methods on the LayeredDepth test set. Specifically, the gains reach 8.1 points on the layers behind a transparent surface. Furthermore, OrDepth predicts the correct number of layers at 91.6\% of synthetic
validation pixels, compared with 2.4\% for a method that predicts a fixed number of depth maps. Ablation studies show
that raw-depth supervision reduces the second-layer error on unseen real objects by 20\%.
\end{abstract}

\section{Introduction}
\label{sec:intro}
Transparent objects such as windows, glass cabinets and bottles are common in daily life. A camera ray that passes
through them meets several surfaces, but a depth map stores only one depth per pixel. Multi-layer depth
estimation~\cite{wen2025layereddepth} predicts the depth of every layer along the ray. A robot needs these layers, for
example, to avoid a glass door and to plan a path beyond it. The number of layers varies across the image. A ray
through a window meets the glass and then the room behind it, while a ray that hits a wall meets one surface. A
prediction therefore has two parts: how many layers a ray meets, and the depth of each. Two public benchmarks evaluate
this task, LayeredDepth~\cite{wen2025layereddepth} and MD-3k~\cite{xu2026md3k}.

However, existing single-image methods for transparent surfaces~\cite{wen2025layereddepth,wen2026seegroup} predict a
fixed number of depth maps, so the number of layers is not modeled. The state-of-the-art method, SeeGroup~\cite{wen2026seegroup},
trains its depth maps with a permutation-invariant max-mixture likelihood, so
that any output may explain any layer. Unlike set prediction in object detection~\cite{carion2020detr}, it has no
counterpart of the ``no object'' class. The number of layers is left to a validity threshold and to the merging of
nearly equal depths at inference. In practice, four distinct layers remain at almost every annotated validation pixel
with the released weights (Fig.~\ref{fig:teaser}). The number of layers is correct at only 2.4\% of synthetic validation pixels. None
of the fake tuples of the LayeredDepth validation set, which query a layer that does not exist, is answered correctly.

These methods are also trained on synthetic data alone. As SeeGroup notes, all existing multi-layer depth estimation
models are trained on LayeredDepth-Syn~\cite{wen2026seegroup}. The layers behind a transparent surface, which we call
the deeper layers, therefore receive no supervision from real images.

To address these limitations, we propose Ordered Depth (OrDepth), a formulation with explicit layer existence that
assigns the $k$-th output to the $k$-th nearest layer (Fig.~\ref{fig:method}). Our key observation is that, unlike the
objects in an image, the layers along a ray are totally ordered by depth, so matching outputs to layers needs no
search. OrDepth sorts the predicted depths at each pixel and matches the first $n$ of them to the $n$ ground-truth
layers by rank. The depth likelihood is evaluated only on these existing layers, and we call it the depth-ordered
likelihood. An existence head predicts whether each layer exists. Because every output is either a specific layer or
absent, the number of layers is given by the existence head and no longer by a fixed number of depth maps
(Fig.~\ref{fig:teaser}). At the counting threshold (Sec.~\ref{sec:count}), OrDepth predicts the correct number of layers at 91.6\% of synthetic validation pixels and answers 91.1\% of the fake tuples correctly, compared with 2.4\% and none for SeeGroup. With all other settings fixed, this likelihood improves the MD-3k accuracy by 5.0 points over the max-mixture likelihood. OrDepth adds only a $1{\times}1$ existence head to the architecture of SeeGroup, so its inference cost is unchanged.

Since the second output is the second layer, OrDepth adds raw-depth supervision on real images
(Sec.~\ref{sec:sensor}). On a transparent object, a standard RGB-D sensor measures the surface behind the object.
Existing datasets treat this reading as an error to be corrected~\cite{sajjan2020cleargrasp,fang2022transcg}. We
instead use it as a label for the second layer. This label comes with every RGB-D dataset of transparent objects and
needs no extra annotation. To the best of our knowledge, OrDepth is the first multi-layer depth estimation method that
uses raw sensor depth to supervise the layer behind a transparent surface. We call the model trained with this label
our final model. On unseen
real objects, this supervision reduces the error of our second layer by 20\%. It also improves the second layer on images from another laboratory and sensor.

In addition, separately trained auxiliary heads can be attached at inference by layer index, without retraining the
depth model (Sec.~\ref{sec:heads}). We use a count head for the number of layers in real images, a background head for
scenes that lie meters behind the glass, and a metric depth head.

Finally, OrDepth keeps the first layer accurate. Training this layer jointly with the deeper layers lowers its accuracy, so OrDepth keeps the first step of the released SeeGroup model frozen and trains only the later steps. With a separately trained first-layer model, initialized from Depth Anything~3~\cite{lin2026da3}, our two-stage model (Sec.~\ref{sec:firstlayer}) reaches the highest published first-layer accuracy, above a single-layer Metric3D~v2 fine-tuned for this layer~\cite{hu2024metric3dv2,wen2025layereddepth}.

On the LayeredDepth test set, our final model is more accurate than published methods in overall quadruplet, triplet and pair-wise accuracy. Specifically, the gains reach 8.1 points on the layers behind a transparent surface.
On MD-3k, it reaches 84.1\% with the background head. This result surpasses the best published result of 82.5\%, which requires a ground-truth transparency mask. With the count and metric depth
heads, it also outperforms each presence variant of the concurrent Depth Any Seen~\cite{xu2026das} on all eight metrics
of its main table. Our contributions are summarized as follows.
\begin{itemize}
\item We propose OrDepth, a depth-ordered formulation with explicit layer existence. It assigns the $k$-th output to the
$k$-th nearest layer and predicts the number of layers, so auxiliary heads can be attached by layer index.
\item We introduce raw-depth supervision, which uses the raw sensor depth on transparent objects as a label for the second layer. To the best of our knowledge, no multi-layer depth estimation method has used this label before.
\item We preserve the first layer with a frozen first step, and we show that a separately trained first-layer model reaches the highest published first-layer accuracy.
\item We achieve the best published results on LayeredDepth and MD-3k, with gains of up to 8.1 points on the layers behind a transparent surface.
\end{itemize}

\section{Related work}
\label{sec:related}

\paragraph{Monocular depth estimation.} Models trained on large mixtures of datasets predict depth from a single image
and generalize across scenes~\cite{ranftl2020towards,yang2024depthanythingv2,hu2024metric3dv2,lin2026da3}. For
transparent and mirror surfaces, such models have been fine-tuned to predict the nearest surface, with pseudo labels
from inpainted images~\cite{costanzino2023tom}. However, one depth per pixel cannot describe both a glass surface and
the scene behind it. In contrast, multi-layer depth estimation predicts every layer along the ray.

\paragraph{Multi-layer depth estimation.} LayeredDepth~\cite{wen2025layereddepth} introduced the task, with a real-world
benchmark of relative depth tuples across layers and the synthetic dataset LayeredDepth-Syn.
SeeGroup~\cite{wen2026seegroup} predicts the layers with a recurrent decomposition module, in which each step extracts a
component from the residual feature map. It trains them with a permutation-invariant max-mixture likelihood and leaves the number of layers to a validity threshold. Both works train on LayeredDepth-Syn alone.
LaRI~\cite{li2025lari} predicts layered ray intersections for objects and scenes with a per-ray stopping index. Other works predict occluded object parts~\cite{li2025amodal}, mixture densities over depth~\cite{bian2026mda}, a selected layer in stereo~\cite{min2025stereolayer}, hidden surfaces from a 3D foundation model~\cite{akola2026z3d}, ordered point layers~\cite{zhang_worldtracing} or the layer behind glass with a diffusion model~\cite{pavlovic2026marigoldv2}. Apart from the stopping index of LaRI, none of these works supervises
layer existence separately from layer depth. The concurrent Depth Any Seen~\cite{xu2026das} models presence with a
multi-Bernoulli likelihood over assignments between components and layers, so its components are not ordered by depth
(Sec.~\ref{sec:das}). In contrast, OrDepth orders its outputs by depth, predicts the number of layers with a separate existence head, and is also supervised on real images.

\paragraph{Set prediction and ordered outputs.} DETR~\cite{carion2020detr} combines a permutation-invariant matching with a ``no object'' class, and Pix2seq~\cite{chen2022pix2seq} ends an ordered sequence with an end token.
Max-mixture objectives are winner-takes-all losses as in multiple choice
learning~\cite{guzmanrivera2012mcl,lee2016mcl,rupprecht2017mcl}, which are known to produce inactive or
interchangeable hypotheses~\cite{letzelter2024mcl,perera2024mcl}. On a line, sorting gives the optimal matching for any convex cost~\cite{santambrogio2015ot}, so rank matching needs no search.

\paragraph{Depth sensing of transparent objects.} On transparent objects, standard RGB-D sensors measure the surface behind the object, not the object itself~\cite{jiang2023review}. Real datasets of transparent objects therefore replace
the raw depth with ground truth from painted copies of the objects~\cite{sajjan2020cleargrasp} or from tracked 3D
models~\cite{fang2022transcg}. Recent studies treat this reading as a source of bias~\cite{liu2026optigeo} or fine-tune
without it~\cite{fan2026gift}. In contrast to the works that correct or discard the reading, OrDepth uses the raw depth on transparent objects as a label for the second layer, without extra annotation (Sec.~\ref{sec:sensor}).

\paragraph{Adapting a frozen network.} Progressive networks~\cite{rusu2016progressive}, ControlNet~\cite{zhang2023controlnet} and side-tuning~\cite{sung2022ladderside,zhang2020sidetuning} train a new path on a frozen network. To preserve the first layer, OrDepth freezes a first-layer model as
the first step of a recurrent decoder, whose later steps read its residual feature map (Sec.~\ref{sec:split}).

\section{Method}
\label{sec:method}

\subsection{Overview}
\label{sec:overview}
Given an image and a pixel $u$, multi-layer depth estimation predicts the depths $t_1(u)<\dots<t_{n(u)}(u)$ of the
layers along the camera ray, whose number $n(u)$ varies by pixel~\cite{wen2025layereddepth}. OrDepth predicts both $n(u)$ and the depths, and its $k$-th output is the $k$-th nearest layer. Fig.~\ref{fig:method} gives an overview. The
model takes a single image and predicts $K$ depth maps, each with an existence probability (Fig.~\ref{fig:method}a,b).
It keeps the recurrent decoder of SeeGroup (Sec.~\ref{sec:setup}), adds a $1{\times}1$ existence head and changes the supervision. During training, the outputs are sorted by depth
at each pixel and matched to the ground-truth layers by rank. The matched outputs receive a depth likelihood, and every
step receives an existence target (Sec.~\ref{sec:ordered}, Fig.~\ref{fig:method}d). The first step is frozen, which preserves the first layer
(Sec.~\ref{sec:split}). On real RGB-D images, the raw sensor depth supervises the second sorted layer
(Sec.~\ref{sec:sensor}, Fig.~\ref{fig:method}e). At inference, the sorted outputs with a high existence probability are the layers (Sec.~\ref{sec:count}), and auxiliary heads are attached by layer index (Sec.~\ref{sec:heads}).

\subsection{Preliminaries}
\label{sec:setup}
LayeredDepth evaluates tuple-wise accuracy on relative depth tuples. A fake tuple queries a layer that does not exist
and is correct only if no depth is predicted for it.

SeeGroup~\cite{wen2026seegroup} predicts $K$ depth maps $d_1,\dots,d_K$ with a recurrent decomposition module. At step $j$, a decomposer extracts a component from the residual feature map, and the remapped component is subtracted before
the next step. Each depth $d_j$ has a Laplace scale $\beta_j$. The $K$ predictions are trained with a max-mixture likelihood, in which each ground-truth layer is explained by its best prediction and each prediction by its closest layer. It is invariant to the order of the predictions. The number of layers is not modeled. At inference, the released SeeGroup model keeps prediction $j$ if the validity
score $-\log(\beta_j-\beta_{\min})$ exceeds 0.01. On the released weights, this score is saturated at every pixel.
The model therefore keeps four layers at almost every annotated validation pixel (Fig.~\ref{fig:teaser}, Sec.~\ref{sec:das}).
Moreover, the predictions are sorted only after inference, so the index $j$ does not correspond to a layer.

\subsection{Depth-ordered likelihood with explicit existence}
\label{sec:ordered}
To assign each output to a layer, we keep the architecture and change the supervision. The layers along a ray are totally
ordered by depth, so the outputs can be matched to them by sorting. We sort the $K$ predicted depths, $d_{(1)}\le\dots\le d_{(K)}$, match the first $n(u)$ of them to the ground-truth layers by rank, and evaluate the Laplace likelihood only on these existing layers,
\begin{equation}
\mathcal{L}_{\text{ord}} = \tfrac{1}{|\mathcal{M}|}\textstyle\sum_u \sum_{k\le n(u)}
\frac{|d_{(k)}(u)-t_k(u)|}{\beta_{(k)}(u)} + \log 2\beta_{(k)}(u).
\end{equation}
Here, $\mathcal{M}$ is the set of matched pairs $(u,k)$ with $k\le n(u)$, and $\beta_{(k)}$ is the scale of the $k$-th sorted
output. As in SeeGroup, predictions and targets are normalized per image~\cite{ranftl2020towards}, and we keep its
gradient-matching loss~\cite{li2018megadepth}, denoted $\mathcal{L}_{\text{grad}}$.

To predict the number of layers, we model the existence of each layer as a separate Bernoulli variable. In each step $j$, a
$1{\times}1$ convolution on the feature of the depth head predicts the existence probability. It is trained with a
binary cross-entropy $\mathcal{L}_{\text{exist}}$ against $[\![j\le n(u)]\!]$, with positives weighted by the ratio of
negatives to positives in the batch. Predictions beyond $n(u)$ receive no depth gradient, and only the existence head decides whether they are kept. Every output is thus either a specific layer or absent, and the number of layers follows from the existence head. The training objective is $\mathcal{L} = \mathcal{L}_{\text{ord}} + \mathcal{L}_{\text{grad}} + \mathcal{L}_{\text{exist}}$. This design follows set prediction in detection~\cite{carion2020detr}, with sorting in place of the bipartite matching
and layer existence in place of the ``no object'' class. Sec.~\ref{sec:ablations} ablates both components.

\subsection{Frozen first step}
\label{sec:split}
To preserve the first layer, we freeze the first step. The steps of the released model already predict the layers from
front to back, and its first step predicts the first layer well. We keep this first step and the released
encoder frozen. Steps 2 to $K$ and the existence head are trained with the objective of Sec.~\ref{sec:ordered} on the
residual feature map of the frozen step (Fig.~\ref{fig:method}a,b). The first output is that of the released model, and
the encoder runs once at inference. Sec.~\ref{sec:firstlayer} replaces the frozen first step with a separately trained
first-layer model.

All outputs are sorted jointly, so where the released model sees through a glass surface, a later step can place a
layer in front of the first output. This layer is matched to the glass and trained toward it
(Fig.~\ref{fig:method}d). The frozen step thus fixes the first output without fixing the first layer.

\subsection{Raw-depth supervision}
\label{sec:sensor}
The synthetic training data label every layer, but real supervision for the deeper layers is hard to obtain. Since the
$k$-th output is the $k$-th layer, a measurement of one known layer can supervise the matching output. A standard RGB-D
sensor measures the surface behind a transparent object, not the object itself. The raw depth on transparent pixels is
therefore a metric label for the second layer, and it is available in every RGB-D dataset of transparent objects. 

Let $r$ be the raw depth and $g$ the ground-truth depth of the first layer. Such datasets provide $g$ together with a
mask of the transparent objects. Let $\mathcal{T}$ be the pixels inside the mask where $r$ is valid and more than
2\,cm behind $g$, and $\mathcal{O}$ the opaque pixels. Since OrDepth predicts depth up to a scale and shift per image, we fit a scale $a$ and a shift $b$ between
the first sorted layer $d_{(1)}$ and $g$ on $\mathcal{O}$ by least squares. The raw-depth loss then trains the second sorted layer toward $r$ (Fig.~\ref{fig:method}e),
\begin{equation}
\mathcal{L}_{\text{raw}} = \tfrac{1}{|\mathcal{T}|}\textstyle\sum_{u\in\mathcal{T}} \big|a\,d_{(2)}(u)+b-r(u)\big|.
\end{equation}
We fine-tune the later steps of our base model, alternating a synthetic batch with the objective $\mathcal{L}$ and a
real batch with $\mathcal{L}_{\text{raw}}$. On both batches, a squared error keeps the existence logits close to those
of the base model, so that the number of predicted layers does not change. The first step stays frozen. We call the
result our final model. The second layer thus needs no label of its own, and the fine-tuning changes neither the
architecture nor the inference cost.

\subsection{Inference and layer counting}
\label{sec:count}
At inference, a layer is kept if its existence probability exceeds a threshold $\tau$. The post-processing of SeeGroup
then removes depths below 0.02, sorts the rest and merges depths closer than 0.02. The $k$-th kept output is the $k$-th layer, and the number of kept outputs is the layer count.

Tuple-wise accuracy favors
recall, since a missed layer makes every tuple that queries it wrong, while an extra layer affects only the fake
tuples at that pixel. For tuple-wise evaluation, we therefore select $\tau$ on the validation set, which gives 0.003 for our base and final models. For counting layers, we use $\tau=0.3$, the
value with the highest count accuracy on synthetic validation (results in Sec.~\ref{sec:das}).

\subsection{Auxiliary heads}
\label{sec:heads}
The number of layers in real images, the depth of a background meters behind the glass, and metric depth are hard to predict from the features shared by the decomposition steps, and adding them to the shared model reduces its accuracy. We therefore predict each of them with a separate auxiliary head, trained in its
own run. A head consists of a frozen pretrained encoder, rank-16 LoRA adapters~\cite{hu2022lora} and a DPT
head~\cite{ranftl2021dpt}. It is attached at inference through a fixed rule on the layer index (Sec.~\ref{sec:ordered}), without retraining the depth model.

\paragraph{Count head.}\label{sec:presence} The count head uses the released encoder and predicts the number of layers $\hat c$ at each pixel, from one to four. It is trained with cross-entropy on the synthetic layers and, at every fourth
step, on real glass segmentation masks~\cite{lin2021gsd}, with two layers at glass pixels and one elsewhere. At inference, the first $\hat c$ layers decoded at $\tau=0.003$ are kept.

\paragraph{Background head.}\label{sec:seethrough} In LayeredDepth, the second layer is mostly centimeters to decimeters behind the glass. In the Reverse subset of MD-3k, it is mostly the scene behind a window, several meters away, which a decoder that sees the whole image predicts better (Sec.~\ref{sec:md3k}). The background head provides such a prediction. On a Depth Anything 3
encoder~\cite{lin2026da3}, a DPT head initialized from the released decoder predicts the background depth as
$d_\perp = d_1(1+s)$ with $s>0$. It is trained with the Laplace likelihood against the second ground-truth layer. At
inference, the second layer is replaced by $d_\perp$ where $s>1.5$.

\paragraph{Metric depth head.}\label{sec:metric} Neither the released model nor ours predicts metric depth, since
their training objective is invariant to the scale and shift of each image. The metric depth head predicts four
increasing metric depths on the Depth Anything 3 encoder, and the $k$-th layer decoded at $\tau=0.3$ takes the $k$-th of them.

\section{Experiments}
\label{sec:experiments}

\subsection{Experimental setup}
\label{sec:exp-setup}
\paragraph{Datasets and metrics.}\label{sec:measure} LayeredDepth~\cite{wen2025layereddepth}
provides 1,200 test images, scored by its official server, and 300 validation images. It reports quadruplet, triplet
and pair-wise accuracy on relative depth tuples, over all tuples (All), over tuples across layers (Mixed) and over
tuples within one layer. It reports the odd layers, because an even layer usually lies close to the preceding one, so Layer 3 and Layer 5 are the second and third layers of our model. MD-3k~\cite{xu2026md3k} annotates 3,161 point pairs on two layers and reports the multi-layer
spatial relationship accuracy (ML-SRA). Its Same and Reverse subsets contain the pairs whose order agrees or differs
between the two layers. We also report per-layer errors on the 500 validation images of LayeredDepth-Syn and metric depth on ClearGrasp~\cite{sajjan2020cleargrasp} and STD~\cite{dai2022dreds}.

\paragraph{Implementation details.} Our base model starts from the released SeeGroup weights (encoder from Depth Anything V2~\cite{yang2024depthanythingv2}, DINOv2 ViT-L~\cite{oquab2024dinov2}). The encoder and the first
step stay frozen. We train the decoder of steps 2 to 4 and the existence head on the 14,800 training images of
LayeredDepth-Syn for 20k steps with $K=4$. Our final model then
fine-tunes the later steps on real RGB-D images (Sec.~\ref{sec:sensor}). Our depth model runs the encoder once and takes
112\,ms for a $720{\times}1280$ image on one RTX~5090, compared with 114\,ms for the released model. Each auxiliary head adds one encoder pass, about 33M trained parameters and 77 to 124\,ms.

\paragraph{Evaluation protocol.} Numbers of other methods are taken from their papers, except for SeeGroup on MD-3k, which we evaluate with the released model. The ablations use the 300 real validation images of LayeredDepth and MD-3k.
We compare models with paired bootstrap 95\% confidence intervals ($B=8000$) over images or pairs.

\begin{table*}[t]
\centering
\footnotesize\renewcommand{\arraystretch}{0.96}
\caption{\textbf{Results on the LayeredDepth test set.} Quadruplet, triplet and pair-wise accuracy (Q / T / P, \%) on the
1,200 test images, with the baselines~\cite{wen2025layereddepth} and SeeGroup from~\cite{wen2026seegroup}
($^\dagger$: Depth Anything V2 backbone). Base and final are OrDepth without and with raw-depth supervision, two-stage is the model of Sec.~\ref{sec:firstlayer}, the last row is final minus SeeGroup, and bold and underline mark the best and second best.}
\label{tab:ld}
\setlength{\tabcolsep}{5pt}
\begin{tabular}{@{}lccccccccccccccc@{}}
\toprule
 & \multicolumn{3}{c}{All} & \multicolumn{3}{c}{Mixed} & \multicolumn{3}{c}{Layer 1} & \multicolumn{3}{c}{Layer 3} & \multicolumn{3}{c}{Layer 5} \\
\cmidrule(lr){2-4}\cmidrule(lr){5-7}\cmidrule(lr){8-10}\cmidrule(lr){11-13}\cmidrule(l){14-16}
Method & Q & T & P & Q & T & P & Q & T & P & Q & T & P & Q & T & P \\
\midrule
Multi-head & 25.32 & 41.65 & 63.95 & 25.44 & 46.22 & 74.91 & 24.16 & 39.85 & 65.59 & 27.60 & 38.39 & 54.22 & 27.11 & 34.28 & 47.33 \\
Index concat. & 26.90 & 45.25 & 66.35 & 28.67 & 52.45 & 80.74 & 24.05 & 41.42 & 66.72 & 30.01 & 41.61 & 55.66 & 29.86 & 40.34 & 52.26 \\
Recurrent & 23.77 & 40.70 & 62.26 & 22.97 & 42.01 & 69.40 & 25.91 & 44.64 & 68.13 & 20.50 & 30.42 & 48.59 & 20.34 & 27.73 & 42.41 \\
Multi-head$^\dagger$ & 61.34 & 70.57 & 82.56 & 60.23 & 71.91 & 90.41 & 65.62 & 74.41 & 85.81 & 54.36 & 60.75 & 72.87 & 51.99 & 56.42 & 63.99 \\
SeeGroup & 70.09 & 74.88 & 82.62 & \textbf{70.84} & \textbf{76.94} & \textbf{92.56} & 72.73 & 77.64 & 87.04 & 63.75 & 66.19 & 69.14 & 60.21 & 62.32 & 64.32 \\
\midrule
Ours, base & 70.60 & \underline{75.70} & 84.69 & 70.02 & \underline{76.86} & 90.92 & 72.69 & 77.68 & 87.12 & \underline{67.52} & \underline{70.06} & 77.02 & \underline{63.99} & \underline{66.09} & \underline{71.24} \\
Ours, final & \underline{70.75} & \underline{75.70} & \underline{84.75} & \underline{70.08} & 76.60 & 90.87 & \underline{72.74} & \underline{77.73} & \underline{87.15} & \textbf{67.75} & \textbf{70.14} & \underline{77.03} & \textbf{66.64} & \textbf{68.23} & \textbf{72.41} \\
Ours, two-stage & \textbf{70.84} & \textbf{75.82} & \textbf{85.81} & 67.98 & 75.03 & \underline{91.17} & \textbf{76.27} & \textbf{80.63} & \textbf{89.56} & 65.63 & 68.45 & \textbf{77.90} & 51.21 & 54.91 & 62.67 \\
\midrule
$\Delta$ final & \gain{0.66} & \gain{0.82} & \gain{2.13} & $-$0.76 & $-$0.34 & $-$1.69 & \gain{0.01} & \gain{0.09} & \gain{0.11} & \gain{4.00} & \gain{3.95} & \gain{7.89} & \gain{6.43} & \gain{5.91} & \gain{8.09} \\
\bottomrule
\end{tabular}
\end{table*}

\subsection{Results on LayeredDepth}
\label{sec:ld}
Tab.~\ref{tab:ld} compares OrDepth with SeeGroup and the earlier baselines on the LayeredDepth test set. Our final model outperforms SeeGroup on all three
metrics of the All subset and on 12 of the 15 evaluation metrics. It exceeds the strongest baseline by 9.4 quadruplet points on All. The gains are concentrated on the deeper layers,
which lie behind a transparent surface. On Layer 3, our final model gains 4.00, 3.95 and 7.89 points over SeeGroup in
quadruplet, triplet and pair-wise accuracy, and on Layer 5 it gains 6.43, 5.91 and 8.09. The Mixed subset contains points on
different layers, which often have large depth differences and are easier to order~\cite{wen2025layereddepth}. Only there
is our final model below SeeGroup, by 0.3 to 1.7 points. Tuple accuracy also reflects the layer count only weakly, since
fake tuples are 2.4\% of the validation quadruplets. On them, SeeGroup answers none correctly and our final model 68.5\% at the
benchmark threshold (Tab.~\ref{tab:abl}).

Our base model, trained on synthetic data only,
already outperforms SeeGroup on the All subset and on 11 of the 15 metrics. It gains 3.8 quadruplet points on both
Layer 3 and Layer 5, while its Layer 1 is that of the released model.

\begin{figure*}[t]
\centering
\includegraphics[width=\linewidth]{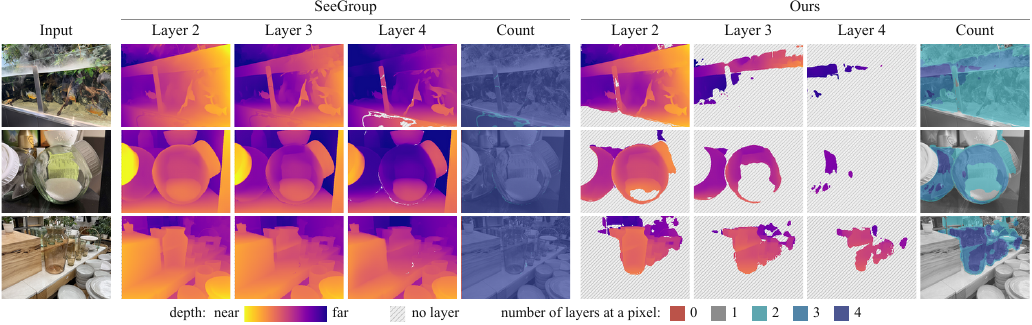}
\caption{\textbf{Qualitative comparison on LayeredDepth validation.} Layers 2 to 4 and the number of layers at each pixel (Count, in color over the gray image) of SeeGroup and our final model ($\tau=0.3$). Layer 1 is the same for both models and omitted.}
\label{fig:qual}
\end{figure*}

\paragraph{Qualitative results.} Fig.~\ref{fig:qual} compares the deeper layers and the layer count of SeeGroup
and our final model on three validation images. SeeGroup fills every layer almost everywhere, while our model predicts a deeper layer only where
one exists, such as the water and the background of the aquarium in the first row.

On the 500 synthetic validation images, our base model also reduces the AbsRel of Layer 3 from 15.77\% to 14.18\% and of Layer 5 from 17.26\% to 15.10\%.

\begin{table}[t]
\centering
\footnotesize\renewcommand{\arraystretch}{0.96}
\caption{\textbf{Results on MD-3k.} ML-SRA (\%) on all 3,161 pairs and on the Same and Reverse subsets (LVP: Laplacian
visual prompting). Bold and underline mark the best and second best among the rows without a ground-truth mask, which only the indented row uses.}
\label{tab:md3k}
\begin{tabular}{@{}lccc@{}}
\toprule
Method & Overall & Same & Reverse \\
\midrule
Depth Anything V2 + LVP~\cite{xu2026md3k} & 75.5 & 93.6 & 52.2 \\
Mask interpolation~\cite{xu2026md3k} & 75.8 & 91.6 & 55.2 \\
\quad with ground-truth mask & 82.5 & 92.7 & 69.2 \\
SeeGroup~\cite{wen2026seegroup} & 73.9 & \textbf{95.0} & 46.6 \\
\midrule
Ours, all steps trained & 81.0 & \underline{94.8} & 63.1 \\
Ours, multi-head decoder & \underline{82.3} & 94.2 & \underline{67.0} \\
Ours, base model & 79.5 & 94.6 & 59.9 \\
Ours, final model & 79.2 & 94.7 & 59.1 \\
\quad + background head & \textbf{84.1} & 93.1 & \textbf{72.4} \\
\bottomrule
\end{tabular}
\end{table}

\subsection{Results on MD-3k}
\label{sec:md3k}
Tab.~\ref{tab:md3k} reports the results on MD-3k under its official assignment of layers. Our final model
reaches 79.2 and our base model 79.5, compared with 75.8 for the best method without a ground-truth transparency
mask and 73.9 for SeeGroup. Our base model outperforms SeeGroup by 5.6 [4.6, 6.5] points, all of it on the Reverse
subset. A single depth order suffices on the Same subset, where our base and final models are within 0.4 points of
SeeGroup. The Reverse subset requires two different orders~\cite{xu2026md3k}, and there our final model raises the
accuracy from 46.6 for SeeGroup to 59.1. 

\paragraph{Background head.} With the background head, our final model reaches 84.1, and 72.4 on the Reverse subset, compared with 82.5 and 69.2 for the method that uses the ground-truth transparency mask. Our model thus surpasses this method without using any mask at inference. The background head (Sec.~\ref{sec:seethrough}) raises the MD-3k accuracy of our final model by 4.9 [3.9, 6.0] points, and the gain comes from the Reverse subset. Our depth-ordered likelihood on the multi-head decoder of LayeredDepth also reaches 82.3 on MD-3k, but it is 3.9 points lower on LayeredDepth validation, a loss that the background head avoids.

\begin{table}[t]
\centering
\footnotesize\renewcommand{\arraystretch}{0.96}
\caption{\textbf{Comparison with Depth Any Seen (DAS)} under its metrics~\cite{xu2026das}
(\%, MAE in layers). DAS is its best presence variant per metric, and ours use the existence head ($\tau=0.3$) or the count head, trained on synthetic data (syn.) or with glass masks (+ masks). Bold and underline mark the best and second best.}
\label{tab:das}
\begin{tabular}{@{}lcccc@{}}
\toprule
 & & \multicolumn{3}{c}{Ours} \\
\cmidrule(l){3-5}
 & & Existence & \multicolumn{2}{c}{Count head} \\
\cmidrule(l){4-5}
Metric & DAS & $\tau=0.3$ & syn. & + masks \\
\midrule
\multicolumn{5}{@{}l}{\emph{LayeredDepth validation}} \\
ACC\,$\uparrow$ & 63.2 & \textbf{73.6} & \underline{72.0} & 70.7 \\
OverPred\,$\downarrow$ & 7.4 & 8.9 & \underline{5.8} & \textbf{1.3} \\
\multicolumn{5}{@{}l}{\emph{MD-3k}} \\
Recall\,$\uparrow$ & 82.6 & \underline{83.8} & 81.7 & \textbf{94.7} \\
OverPred\,$\downarrow$ & \underline{8.6} & 16.2 & 9.6 & \textbf{2.4} \\
Pattern ACC\,$\uparrow$ & 65.9 & 54.1 & \underline{72.9} & \textbf{92.0} \\
\multicolumn{5}{@{}l}{\emph{Synthetic validation}} \\
Count ACC\,$\uparrow$ & \underline{95.0} & 91.6 & \textbf{95.5} & \textbf{95.5} \\
MAE\,$\downarrow$ & \underline{0.067} & 0.107 & \textbf{0.061} & \textbf{0.061} \\
AbsRel\,$\downarrow$ & 17.2 & \textbf{14.7} & -- & \underline{14.8} \\
\bottomrule
\end{tabular}

\medskip
\caption{\textbf{Ablation study} (\%). Q is the quadruplet accuracy on the real tuples of the LayeredDepth
validation set, Fake the share of fake tuples answered correctly, and DA3 is Depth Anything 3~\cite{lin2026da3}. Bold and underline mark the best and second best among ours.}
\label{tab:abl}
\begin{tabular}{@{}lccc@{}}
\toprule
 & \multicolumn{2}{c}{Validation} & MD-3k \\
\cmidrule(lr){2-3}\cmidrule(l){4-4}
Variant & Q & Fake & ML-SRA \\
\midrule
Ours, base model & 76.0 & 68.2 & 79.5 \\
\quad + raw-depth supervision & \underline{77.1} & 68.5 & 79.2 \\
\quad + monotonic increments & 75.8 & \textbf{75.7} & 79.6 \\
\quad $-$ frozen first step & 74.6 & 65.9 & 81.0 \\
\quad $-$ frozen, $-$ existence & 75.5 & 0.6 & 77.9 \\
\quad $-$ ordered likelihood & 73.6 & \underline{72.0} & 74.5 \\
\quad $-$ frozen, $-$ ordered & 73.6 & 71.8 & 73.7 \\
\midrule
Joint training on DA3 & 75.4 & 54.3 & \underline{81.9} \\
Two-stage model & \textbf{77.7} & 64.4 & 80.5 \\
\quad $-$ adapter branch & 76.8 & 66.9 & \textbf{84.0} \\
\midrule
SeeGroup~\cite{wen2026seegroup} & 74.2 & 0.0 & 73.9 \\
\bottomrule
\end{tabular}
\end{table}

\subsection{Layer counting and comparison with Depth Any Seen}
\label{sec:das}
\paragraph{Layer counting.} At $\tau=0.3$ (Sec.~\ref{sec:count}), the layer count of our final model is correct at 91.6\% of synthetic pixels, compared with 2.4\% for the released SeeGroup model. At this threshold, our final model answers 91.1\%
of the fake tuples of the LayeredDepth validation set correctly. On real ClearGrasp~\cite{sajjan2020cleargrasp}
images, it predicts a second layer at 0.7\% of opaque and 97.6\% of transparent pixels.

The auxiliary count head (Sec.~\ref{sec:presence}) raises the count accuracy to 95.5\% of synthetic pixels. On MD-3k, which it never saw, it predicts a second layer at 97.3\% of
the transparent points and 2.6\% of the opaque points. A monotonic parameterization of the later depths improves fake-tuple accuracy at $\tau=0.003$ but not at $\tau=0.3$, so we keep it as an ablation.

\paragraph{Depth Any Seen.} The concurrent Depth Any Seen~\cite{xu2026das} evaluates presence, count and order. Its variants that model presence lose ordering accuracy, from 67 to 59--63 on LayeredDepth. Under its metrics (Tab.~\ref{tab:das}), with the count head and the metric depth head, our final model outperforms each of its four
presence variants on all eight metrics of its main table. The count head is trained with public glass masks, which
Depth Any Seen does not use. Trained on synthetic data only, it still outperforms all variants on LayeredDepth and on the count metrics.  

\subsection{Ablation study}
\label{sec:ablations}
Tab.~\ref{tab:abl} removes one component of OrDepth at a time.

\paragraph{Depth-ordered likelihood.} The depth-ordered likelihood has the largest effect. With the
first step frozen, only the likelihood of the later steps differs. The depth-ordered likelihood then improves MD-3k by
+5.00 [4.11, 5.95] and the real validation tuples by +2.40 [0.68, 4.54], while the Layer 1 subset changes by $-0.03$.
With all steps trained, it improves MD-3k by +7.3 [6.2, 8.4]. On the multi-head decoder of LayeredDepth, it improves
the validation quadruplet accuracy by +6.1 [1.9, 10.6]. SeeGroup reports an ordered variant (Ordered Distribution) to be worse than the max-mixture on the deeper layers. It does not specify how this variant supervises layers that do not exist at a pixel. When these layers are excluded from the likelihood, the depth-ordered formulation outperforms the max-mixture on
both benchmarks, and most of the gain comes from the likelihood itself. Without the existence head, the depth-ordered
model reaches 77.9 on MD-3k, higher than every max-mixture model we trained.

\begin{figure*}[t]
\centering
\includegraphics[width=\linewidth]{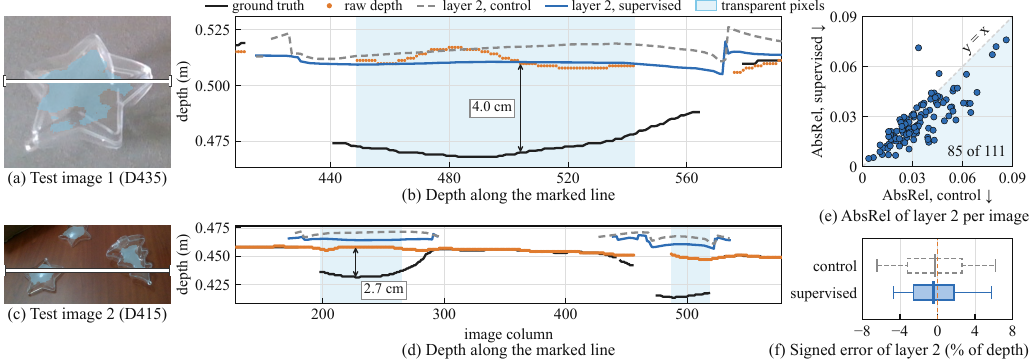}
\caption{\textbf{Raw sensor depth as a label for the second layer.} (a,c) Two ClearGrasp test images of unseen objects (transparent pixels tinted, white line: the row plotted in b,d). (b,d) Depth along this row. (e) AbsRel of the second layer on the 111 test images, lower with supervision for the 85 below the diagonal. (f) Signed error over all transparent pixels, whose interquartile range (IQR) falls from 5.8\% to 4.3\% of depth.}
\label{fig:sensor}
\end{figure*}

\paragraph{Existence head.} The existence head adds the layer count.
Without it, the model answers 0.6\% of the fake tuples correctly and counts the layers correctly at 2.9\% of pixels.
With it, these rates are 66\% and 70\% at $\tau=0.003$, and MD-3k improves by 3.1 points. On the multi-head decoder, it increases fake-tuple accuracy by 49 points.

\paragraph{Frozen first step and joint sorting.} Freezing the released first step changes
the real validation tuples by +1.4 [$-0.8$, +3.9]. Training the first step as well changes the
first-layer tuples among them by $-2.1$ [$-5.2$, +0.4]. Sorting all outputs jointly also matters. Keeping the first
output at rank one and sorting only the later steps lowers the MD-3k accuracy of our base model by
0.79 [0.38, 1.23], all on the Reverse subset.

\subsection{Raw-depth supervision}
\label{sec:rawexp}
Both benchmarks are ordinal, so we evaluate raw-depth supervision (Sec.~\ref{sec:sensor}) with metric depth on real
RGB-D data. We fine-tune for 2k steps on the 173 real validation images of ClearGrasp~\cite{sajjan2020cleargrasp} and evaluate on the 113 test images, whose
five objects do not appear in training (111 pass the alignment fit). The control run uses no raw-depth loss.

On the unseen objects, the AbsRel of the second layer with respect to the raw depth decreases from 0.034 for the control to 0.027, a reduction of 20\%, and the first layer does not change. The supervised second layer is closer to the raw depth on 85 of
the 111 test images (Fig.~\ref{fig:sensor}). It is also 0.0035 [0.0015, 0.0054] closer to the raw depth than the
second layer of the released model (0.0274 vs.\ 0.0309). The improvement generalizes to a different sensor.
On STD-CatNovel~\cite{dai2022dreds}, with unseen scenes and object categories, our final model improves the second
layer by 0.0043 [0.0040, 0.0045] over the control.

On the LayeredDepth test set, the supervision raises Layer 5 by 2.65 quadruplet points and All by 0.15. These results show that real RGB-D data can supervise the deeper layers without extra annotation. Longer fine-tuning reduces the error further, and one model trained on two RGB-D datasets improves the second layer on both.

\subsection{First-layer model}
\label{sec:firstlayer}
On the first-layer benchmark of LayeredDepth, Metric3D~v2~\cite{hu2024metric3dv2} fine-tuned on LayeredDepth-Syn reaches 75.2
quadruplet accuracy~\cite{wen2025layereddepth}, while the first layer of SeeGroup and of our base model reaches 72.7.
Joint training does not close this gap. When the four steps are trained jointly on a Depth Anything 3 encoder~\cite{lin2026da3}, the first-layer quadruplet accuracy on validation falls from 75.6 for the pretrained model to 74.8, as in negative transfer between tasks~\cite{standley2020tasks}.

We therefore train a first-layer model from Depth Anything 3 on the first layer alone and freeze it as the first step.
The later steps are trained on its residual feature map and on an adapter branch, a second pass of its encoder with
new LoRA adapters. This two-stage model improves the first-layer tuples of the validation set by 6.3 [2.4,
11.4] points over joint training. On the test set, it reaches 76.27 Layer 1 quadruplet accuracy, the
highest published result (Tab.~\ref{tab:ld}). It is 3.5 points above SeeGroup and also above the fine-tuned single-layer model. This gain comes at a cost on the deeper layers. On the test set, Mixed, Layer 3
and Layer 5 drop by 2.04, 1.89 and 12.78 points relative to our base model. 

Our final model therefore keeps the first step of the released model.

\section{Conclusion}
\label{sec:conclusion}
We have presented OrDepth, a depth-ordered formulation of multi-layer depth estimation with explicit layer existence. Matching
the sorted outputs to the ground-truth layers by rank assigns the $k$-th output to the $k$-th nearest layer, and an
existence head predicts the number of layers. This correspondence turns the raw depth of RGB-D sensors into a label for the second layer, without extra annotation, and lets auxiliary heads be attached at inference without retraining. Our final model runs
at the inference cost of SeeGroup and outperforms published methods on LayeredDepth and MD-3k, with the largest gains
on the deeper layers. A separately trained first-layer model reaches the highest published first-layer accuracy. A single model that is accurate on all layers and training on more RGB-D datasets of transparent objects are left for future work.

\clearpage

\section*{LLM Usage Statement}
We used Claude (Anthropic) to write code, to design, run and analyze experiments.

{
    \small
    \bibliographystyle{ieeenat_fullname}
    \bibliography{refs}
}

\end{document}